\pdfoutput=1
\documentclass[10pt,twocolumn,letterpaper]{article}
\usepackage[letterpaper,margin=0.8in,columnsep=0.3in]{geometry}
\usepackage[T1]{fontenc}
\usepackage{newtxtext}
\usepackage{helvet}
\usepackage{courier}
\usepackage{placeins}
\usepackage{xcolor}
\usepackage[hyphens]{url}
\usepackage{graphicx}
\usepackage{natbib}
\bibpunct{(}{)}{;}{a}{}{,}
\usepackage{caption}
\usepackage{algorithm}
\usepackage{algorithmic}
\usepackage{booktabs}
\usepackage{amsmath}
\usepackage{amssymb}
\definecolor{linkblue}{rgb}{0.21,0.49,0.74}
\usepackage[breaklinks,colorlinks,allcolors=linkblue]{hyperref}

\newcommand{\Hset}{\mathcal{H}}
\newcommand{\Uset}{\mathcal{U}}
\newcommand{\Pset}{\mathcal{P}}
\newcommand{\Fz}{\mathcal{F}_0}

\title{NeuroState: Robust Attribution of Neural Context Transitions under Delayed and Unreliable EEG--fMRI Observations}
\author{Md Shihabul Islam Shovo \quad Nishi Kanta Paul\\
NIMISHES Lab, Dhaka, Bangladesh\\
{\small \texttt{\{shihabul900, nishikantapaul108\}@gmail.com}}}
\date{}

\begin{document}

\maketitle

\begin{abstract}
An apparent transition in simultaneous EEG--fMRI need not reflect a change in neural dynamics: altered hemodynamic timing, transient artifacts and acquisition errors can produce similar signatures. We present NeuroState, which couples a switching latent dynamical model with physiologically constrained EEG and BOLD observation models and compares five local hypotheses at each candidate event: no change, neural regime switch, hemodynamic timing change, transient artifact and mixed change. Hypotheses are scored on a post-event attribution window over a prespecified set of plausible observation models; a robust rule returns a unique explanation, a plausible set or a rejection, and its weights forecast a later, disjoint window. In known-cause simulations, NeuroState reduced unique verdicts on observationally near-equivalent events from 38.6\% to 17.2\% relative to integrated Bayesian model selection and lowered selective risk at 80\% coverage from 0.139 to 0.104, at a cost of 4.3 points in neural-switch recall. Its forecasting advantage over integrated Bayes and stacking grew with observation-model misspecification inside the nuisance set, declined outside it, and had a bounded cost under correct specification. On 24 held-out participants of a public EEG--fMRI dataset, it reduced future BOLD negative log predictive density relative to stacking by $8.2\times10^{-3}$ nats per region-volume (95\% CI 2.6 to $13.9\times10^{-3}$), with no reliable EEG gain. Acquisition-clock offsets remained partly confused with hemodynamic latency changes. The code is publicly available at \url{https://github.com/Shihabul-Shuvo/NeuroState}.

\end{abstract}

\section{Introduction}

Simultaneous EEG--fMRI pairs millisecond electrophysiology with whole-brain hemodynamic imaging \citep{huster2012methods}, and switching latent dynamical models are a natural description of context-dependent brain activity \citep{taghia2018uncovering,linderman2017bayesian,kim2025unsupervised}. A change in the recorded signals, however, need not be a change in neural dynamics. BOLD reflects neural activity through a delayed hemodynamic response whose latency and shape vary across regions and participants \citep{handwerker2004variation,rangaprakash2018hemodynamic}, in-scanner EEG carries residual gradient and ballistocardiogram artifacts \citep{allen1998identification,allen2000method}, and head motion produces abrupt BOLD changes \citep{power2012spurious}. A model that maps every change to a regime switch over-reports neural transitions, whereas one that treats every cross-modal discrepancy as noise misses genuine ones.

The underlying question is one of attribution: which explanation of a candidate change is supported by temporally appropriate evidence from both modalities, and when is no explanation uniquely supported? Multiscale dynamical models fuse asynchronous modalities \citep{erturk2025dynamical,azizeddin2026learning}, physics-aware models represent indirect observation \citep{friston2003dynamic,bae2026latent}, and model evidence has been used to separate system from observer effects \citep{fagerholm2025using}. Ordinary evidence comparison, however, assumes a correct observation model. In EEG--fMRI, hemodynamic shape, noise scales and artifacts are uncertain, and evidence computed under a misspecified model can be confidently wrong exactly where explanations are nearly equivalent \citep{lindquist2009modeling,grunwald2017inconsistency}.

NeuroState treats attribution as robust, time-ordered model comparison. Five constrained local hypotheses derived from one fitted generative model are scored on a post-event attribution window over a prespecified set of plausible observation models, and a robust rule returns a unique explanation, a plausible set, or a rejection. The same robust weights forecast a later, disjoint window, so attribution is judged by its prospective predictive value rather than by reconstruction. Because integrated Bayesian averaging is optimal under correct specification, we frame the predictive claim as robustness to misspecification \citep{yao2018using} and test it against integrated Bayes and stacking over the identical hypotheses.

The main contributions of this work are summarized as follows:
\begin{itemize}
\item A competing-hypothesis formulation of EEG--fMRI transitions with explicit no-change, mixed and unresolved outcomes, in which all hypotheses share one generative model.
\item A robust predictive rule in which worst-case evidence margins over a shared nuisance set determine both the reported explanation and the forecast weights.
\item An evaluation that combines known-cause simulations, a misspecification sweep, and participant-held-out forecasting with controlled nuisance injections on public EEG--fMRI data.
\end{itemize}

\section{Related Work}

\paragraph{Switching and multiscale latent dynamics.}
Switching state-space models describe nonstationary time series through a discrete regime that selects among linear dynamical systems \citep{ghahramani2000variational}, with recurrent and Gaussian-process extensions that make switching state-dependent and more interpretable \citep{linderman2017bayesian,hu2024modeling}. Bayesian switching models of fMRI have linked hidden brain states to task performance \citep{taghia2018uncovering}. Recent work learns switching models from multimodal recordings with different timescales \citep{kim2025unsupervised}, estimates regime-specific neural timescales \citep{gong2026inferring}, and fuses asynchronous modalities with missing samples in nonlinear latent models \citep{erturk2025dynamical}, including behaviorally relevant components \citep{azizeddin2026learning}. In these models a change in the observation process is either absorbed into the regime variable or treated as noise; NeuroState instead asks whether an inferred change is better explained by the dynamics or by the measurement.

\paragraph{EEG--fMRI integration and hemodynamic confounds.}
EEG--fMRI analysis must contend with scanner artifacts in the EEG \citep{allen1998identification,allen2000method,huster2012methods} and with a hemodynamic response that varies across regions and individuals \citep{handwerker2004variation}. Mis-modeling the response biases inference \citep{lindquist2009modeling}, and its variability alone can produce spurious BOLD connectivity differences \citep{rangaprakash2018hemodynamic}. Dynamic causal modeling embeds a hemodynamic forward model \citep{friston2003dynamic}, and recent work studies directed structure from indirect neuroimaging observations \citep{bae2026latent}, fuses concurrent EEG and fMRI by group joint decomposition \citep{phadikar2026group}, and reports delayed hemodynamic timing in EEG--BOLD coupling after stroke \citep{sirpal2026condition}. These studies model the observation physics, but they do not compare null, neural, hemodynamic, artifact and mixed explanations of a specific event or test whether such a comparison improves later predictions.

\paragraph{Model comparison under misspecification.}
Bayesian model selection is standard in neuroimaging \citep{stephan2009bayesian}, and \citet{fagerholm2025using} use noise and model evidence to distinguish system from observer effects, the closest idea to ours. Evidence-weighted forecasting is Bayesian model averaging \citep{hoeting1999bayesian}, which is optimal only when the true model is among the candidates; otherwise stacking of predictive distributions is the established alternative \citep{yao2018using}, and Bayesian updating itself can be inconsistent \citep{grunwald2017inconsistency}. Robust Bayesian analysis studies conclusions over sets of priors and models \citep{berger1994overview}, and selective prediction trades coverage for risk \citep{geifman2017selective}. NeuroState combines these ideas in a branch-defined rule for local EEG--fMRI hypotheses, evaluated with proper scoring rules \citep{gneiting2007strictly}.

\section{Method}

\begin{figure*}[t]
\centering
\includegraphics[width=\textwidth]{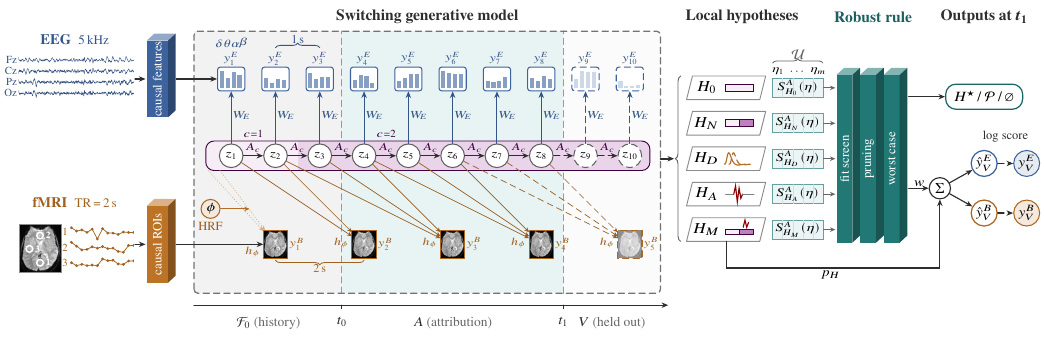}
\caption{Overview of NeuroState. EEG (1\,s) and BOLD (2\,s) are read out from a shared switching latent state, instantaneously and through a delayed hemodynamic response. Five local hypotheses are scored on window $A$ over the nuisance set $\Uset$; the robust rule returns a verdict and weights $w$ that forecast window $V$.}
\label{fig:arch}
\end{figure*}

NeuroState has three parts (Figure~\ref{fig:arch}): a switching latent dynamical model with modality-specific observation models, local hypotheses evaluated at candidate events, and a robust rule that maps hypothesis evidence to a verdict and a forecast. Global parameters are fitted once on training participants; attribution and forecasting are inference procedures applied afterwards.

\subsection{Generative Model}

For participant $s$ and a 1\,s latent grid, a neural state $z_t\in\mathbb{R}^d$ evolves under a discrete context $c_t\in\{1,\dots,K\}$ and known task covariates $u_t$:
\begin{equation}
c_t\sim p_\psi(c_t\mid c_{t-1},u_t),\quad
z_{t+1}=A_{c_t}z_t+B_{c_t}u_t+\epsilon_t,
\label{eq:dyn}
\end{equation}
with $\epsilon_t\sim\mathcal{N}(0,Q_{c_t})$ and transition parameters $\psi$ under a sticky prior. Task covariates inform but never determine $c_t$, so changes within a task block remain representable. EEG features $y^E_j$, computed over a window ending near $t^E_j$, are an instantaneous read-out of the window-averaged state $\bar z_j$,
\begin{equation}
y^E_j=W_E\bar z_j+G_Ea^E_j+\epsilon^E_j,\qquad \epsilon^E_j\sim\mathcal{N}\bigl(0,\Sigma_E(q^E_j)\bigr),
\label{eq:eeg}
\end{equation}
where $W_E$ is a read-out matrix, $G_Ea^E_j$ a sparse nuisance term, and the noise grows with observed quality indicators $q^E_j$ such as residual gradient power or channel dropout. BOLD in parcel $p$ is measured at the actual acquisition times $t^B_n$ through a hemodynamic response $h$:
\begin{equation}
\begin{aligned}
\mu^B_{n,p}&=b_{s,p}+\sum_{\ell=0}^{L}h(\ell;\phi_{s,p})\,[W_Bz]_{t^B_n-\ell}+D_{B,p}a^B_n,\\
y^B_{n,p}&\sim\mathcal{N}\bigl(\mu^B_{n,p},\,\sigma^2_{B,p}(q^B_n)\bigr).
\end{aligned}
\label{eq:bold}
\end{equation}
Here $b_{s,p}$ is a baseline, $W_B$ a read-out matrix and $D_{B,p}a^B_n$ a nuisance term, and $h(\ell;\phi)=\beta\,g(\ell-\lambda;\theta)$ is a double-gamma response with amplitude $\beta$, latency offset $\lambda$ and dispersion $\theta$. Participant- and parcel-level $\phi_{s,p}$ are shrunk toward a population reference and are constant within a run, because a freely time-varying response could explain away nearly any neural change. Global parameters are fitted by maximizing a structured variational lower bound on the EEG and BOLD likelihoods in three stages (stationary dynamics; switching with hemodynamic priors; quality-conditioned noise and nuisance terms), which keeps nuisance components from absorbing variation before a neural latent has formed.

\subsection{Local Competing Hypotheses}

A candidate event $t_0$ is proposed when the filtered switch probability, computed from data up to $t_0$, exceeds a validation-set threshold. Let $\Fz$ be the history up to $t_0$, $A=(t_0,t_1]$ the attribution window and $V=(t_1,t_2]$ a disjoint forecast window. The five hypotheses $\Hset=\{H_0,H_N,H_D,H_A,H_M\}$ share all global parameters and differ by one prespecified local change: $H_0$ keeps regime, response and noise; $H_N$ allows one regime switch near $t_0$; $H_D$ allows a bounded, smooth latency and dispersion deviation of $h$; $H_A$ allows a localized anomaly of at most 4\,s of EEG features or two BOLD volumes; and $H_M$ combines at least two of these under a small prior. Without $H_0$, every proposal would receive some cause. An unresolved outcome is a decision to report several hypotheses, not a sixth generative class. For a nuisance setting $\eta$, the attribution score is the log predictive density on $A$,
\begin{equation}
S^A_H(\eta)=\log\sum_{\vartheta\in\Theta_H}\pi(\vartheta\mid H)\,p\bigl(Y^E_A,Y^B_A\mid\Fz,U_A,\vartheta,\eta\bigr),
\label{eq:score}
\end{equation}
where $U_A$ are the known task covariates in $A$ and $\vartheta$ ranges over a fixed grid of local changes (switch time and target regime, response deviation, or anomaly onset and channel block). Marginalizing over $\vartheta$ accounts for each hypothesis's flexibility without a separate complexity penalty. Given $\vartheta$, $\eta$ and the pre-event regime, and with nuisance terms represented as Gaussian components, the model is linear-Gaussian once the state is augmented with $L$ lags, so each term is computed by Kalman filtering at the actual EEG and BOLD timestamps. Because $A$ contains the delayed BOLD response, attribution is retrospective with respect to $t_0$.

\subsection{Robust Predictive Rule}

Hemodynamic parameters and noise scales are uncertain. We encode this uncertainty in a finite nuisance set $\Uset=\{\eta_1,\dots,\eta_m\}$ with bounds estimated on validation participants and a prior $\rho_\eta$ that every method uses identically. Unlike $H_D$, which allows a change at $t_0$, a nuisance setting perturbs the observation model over the whole history and window, for every hypothesis alike. The robust margin between two hypotheses is
\begin{equation}
M(H,H')=\min_{\eta\in\Uset}\bigl[S^A_H(\eta)-S^A_{H'}(\eta)\bigr].
\label{eq:margin}
\end{equation}
The rule (Algorithm~\ref{alg:rule}) has three steps. An absolute-fit screen standardizes scores as $\zeta_H(\eta)=(S^A_H(\eta)-\mu_A)/\sigma_A$, with $\mu_A,\sigma_A$ the mean and standard deviation of the nominal no-change score on validation events; $H$ is admissible if $\max_{\eta}\zeta_H(\eta)\ge-\gamma$, which detects events that no candidate explains. The plausible set keeps admissible hypotheses that no admissible rival robustly dominates,
\begin{equation}
\Pset=\{H\in\Hset_{\mathrm{adm}}:\,M(H',H)\le\tau\ \ \forall H'\in\Hset_{\mathrm{adm}}\}.
\label{eq:plausible}
\end{equation}
Members of $\Pset$ are weighted by their worst-case score $\underline{S}_H=\min_{\eta}S^A_H(\eta)$,
\begin{equation}
w^{\mathrm{R}}_H=\frac{\pi_H\exp(\underline{S}_H/T_c)}{\sum_{H'\in\Pset}\pi_{H'}\exp(\underline{S}_{H'}/T_c)},\qquad H\in\Pset,
\label{eq:weights}
\end{equation}
with hypothesis priors $\pi_H$ and temperature $T_c$, and the forecast for window $V$ is
\begin{equation}
p_{\mathrm{NS}}(Y_V\mid\Fz,Y_A)=\sum_{H\in\Pset}w^{\mathrm{R}}_H\sum_{\eta\in\Uset}\rho_\eta\,p_H(Y_V\mid\Fz,Y_A,\eta).
\label{eq:forecast}
\end{equation}
If no hypothesis is admissible, the event is rejected and the forecast is the model's no-attribution predictive with covariance inflated by $\kappa\ge1$. A unique verdict corresponds to $|\Pset|=1$. Component forecasts use the prior $\rho$ rather than a posterior over $\eta$, because a short window gives an unreliable estimate of $\eta$. The thresholds $\tau,\gamma,\kappa,T_c$ and normalizers are fixed on validation participants; since they change the forecast, the forecasting experiment tests the robustness mechanism itself.

\begin{algorithm}[t]
\caption{Time-ordered attribution and forecast at one event}
\label{alg:rule}
\begin{algorithmic}[1]
\REQUIRE fitted model; $\Uset,\rho,\pi$; thresholds $\tau,\gamma,\kappa,T_c$; normalizers $\mu_A,\sigma_A$ (all fixed on validation)
\STATE Propose $t_0$ from data up to $t_0$; wait until $t_1$ and collect $Y_A$
\FOR{$H\in\Hset$ and $\eta\in\Uset$}
\STATE Compute $S^A_H(\eta)$ by Kalman filtering (Eq.~\ref{eq:score})
\ENDFOR
\STATE $\Hset_{\mathrm{adm}}\leftarrow\{H:\max_\eta \zeta_H(\eta)\ge-\gamma\}$
\IF{$\Hset_{\mathrm{adm}}=\varnothing$}
\RETURN rejection $\varnothing$ and the $\kappa$-inflated no-attribution forecast
\ENDIF
\STATE Form $\Pset$ (Eq.~\ref{eq:plausible}) and weights $w^{\mathrm{R}}$ (Eq.~\ref{eq:weights})
\RETURN verdict $H^\star$ if $|\Pset|=1$, else $\Pset$; forecast of $V$ (Eq.~\ref{eq:forecast})
\end{algorithmic}
\end{algorithm}

\subsection{Comparators and Identifiability}

Integrated Bayes weights each pair $(H,\eta)$ by $w^{\mathrm{B}}_{H,\eta}\propto\pi_H\rho_\eta\exp\bigl(S^A_H(\eta)/T_c\bigr)$ and mixes the corresponding forecasts; nominal Bayesian model averaging (BMA) does the same at a single nominal setting $\hat\eta$; stacking learns fixed weights over the five nuisance-averaged forecasts by maximizing the leave-one-event-out log score on validation participants \citep{yao2018using}. If the model were correctly specified, integrated Bayes would be optimal in expected log score, and the robust rule, which discards evidence through screening, pruning and worst-case weighting, could not do better in expectation. We therefore fix a non-inferiority margin $m_0$ for the per-event cost under correct specification before testing.

Two hypotheses can be distinguished only if their predictive distributions on $A$ differ. Under equal priors, the Bayes-optimal two-way error is
\begin{equation}
e^*(H,H')=\tfrac12\bigl(1-\mathrm{TV}(P^A_H,P^A_{H'})\bigr),
\label{eq:bayeserror}
\end{equation}
with $\mathrm{TV}$ the total variation distance. We use this standard identity as a diagnostic, estimating $e^*$ by Monte Carlo in simulation, since no model capacity removes an ambiguity that the observations do not resolve.

\section{Experimental Setup}

\subsection{Data and Causal Preprocessing}

We use OpenNeuro ds007216 (version 1.2.0), a multi-session simultaneous EEG--fMRI dataset of healthy adults performing a gradual-onset continuous performance task and a resting condition with intermittent experience sampling \citep{shareeftrudeau2026multisession}. EEG was recorded at 5\,kHz from 31 scalp channels with ECG and four carbon-wire loops, and BOLD with a 2\,s repetition time at 2\,mm isotropic resolution. Of 186 runs with both modalities from 24 participants, we excluded four runs whose EEG lacks scanner-trigger markers, one run with an unexplained trigger--volume mismatch, and seven runs in which more than 20\% of volumes exceeded 0.5\,mm framewise displacement, leaving 174 runs (about 28.5\,h).

Every input to a forecast issued at $t_1$ must depend only on raw data acquired before $t_1$ and on parameters fitted on training participants. Gradient and ballistocardiogram artifacts were therefore removed with templates from preceding epochs and heartbeats only \citep{allen2000method,allen1998identification}, filters were causal with their group delay absorbed into the latent grid, and channel rejection and normalization used training or run-prefix statistics. EEG features are log band power (delta to beta) per channel on the 1\,s grid, projected to 24 principal components fitted on training participants. BOLD was realigned to the first volume, registered to the atlas, averaged within the 100 Schaefer parcels \citep{schaefer2018local}, and denoised with a causal high-pass filter and prefix-estimated nuisance regression. Rerunning the pipeline on data truncated at 64 random forecast origins reproduced all inputs up to $t_1$ within $10^{-6}$. An offline pipeline with zero-phase filtering and full-run templates was used only for a sensitivity analysis.

\subsection{Known-Cause Simulations}

The simulator matches the real observation structure: a switching linear model ($d=8$, $K=3$), 24 EEG features at 1\,s, 100 parcels at a 2\,s repetition time, and participant-level hemodynamic variation. No-change, neural, hemodynamic, artifact and mixed events occur at equal rates, and acquisition-clock errors are generated separately. Sixty simulated participants are split equally into training, validation and test sets. Training and validation generators use double-gamma responses and broadband artifacts, whereas test generators use a nonlinear hemodynamic model \citep{friston2003dynamic} and narrowband artifacts. Of 7{,}500 test events, the 1{,}500 whose estimated $e^*$ between the true class and its closest rival is at least 0.35 are labeled near-equivalent. A misspecification sweep varies $\delta\in[0,1.5]$, which jointly moves the hemodynamic family toward the nonlinear model, scales noise variances (by 1.6 at $\delta=1$) and shifts the artifact spectrum; $\Uset$ is built from validation generators to cover $\delta\le1$, and each level has 2{,}000 test events.

\subsection{Protocol, Comparators and Metrics}

\begin{figure*}[t]
\centering
\includegraphics[width=\textwidth]{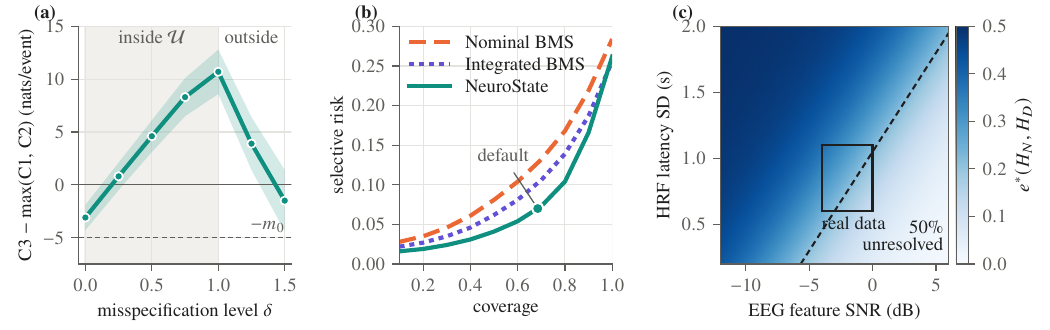}
\caption{Simulation results. (a) Log-score difference between NeuroState and the stronger of integrated Bayes and stacking (band: 95\% CI; shading: inside $\Uset$). (b) Risk--coverage curves; marker: default operating point. (c) Estimated $e^*(H_N,H_D)$ with NeuroState's 50\% unresolved contour (dashed) and the real-data operating range (box).}
\label{fig:sim}
\end{figure*}

Participants form six fixed groups of four; each outer fold uses one group for testing, the next for validation and the remaining four for training, with three seeds per fold. On validation data we set $d=16$, $K=3$, $|\Fz|=60$\,s, $|A|=16$\,s, $|V|=20$\,s and a detector rate of 24 proposals per hour (612 test events with complete windows). $\Uset$ contains 27 settings, from latency offsets of $\{-1,0,+1\}$\,s and EEG and BOLD noise scales of $\{0.8,1,1.25\}$, with uniform $\rho$; $\pi=(0.40,0.18,0.18,0.18,0.06)$ for $(H_0,H_N,H_D,H_A,H_M)$; $\tau=2$ nats, $\gamma=2.5$, $\kappa=1.6$, $T_c=1$; and $m_0=5$ nats per event from the noise floor of paired score differences in validation simulations. All values were frozen before testing.

All forecasters share the trained model, $\Fz$, $Y_A$, $\Uset$, $\rho$ and calibration budget: no attribution (C0), nominal BMA (C1n), integrated Bayes (C1), stacking (C2) and NeuroState (C3). Validation identified stacking as the stronger ordinary comparator. For attribution we also compare the filtered switch posterior of the same model (SLDS posterior), an adaptation of system/observer evidence \citep{fagerholm2025using} that contrasts $H_N$ with a pooled observation explanation, and nominal and integrated Bayesian model selection (BMS) over the five hypotheses. In simulation, macro-F1 (F1), the share of non-neural events attributed to $H_N$ (FN) and neural-switch recall (Rec$_N$) use forced choices: the top-weighted hypothesis for the other methods and the maximizer of $\pi_H\exp(\underline{S}_H/T_c)$ for NeuroState. OC is the share of near-equivalent events given a unique verdict, where a top posterior weight of at least 0.9 counts as unique for the other methods; SR is the error among the 80\% most confident decisions, ranked by the robust margin or the posterior maximum; ECE is the expected calibration error of the top weight. The primary real-data outcome is the BOLD negative log predictive density (NLL) on $V$ per region-volume, averaged within participants, with participant-level bootstrap 95\% confidence intervals (10{,}000 resamples) and Holm correction across the two primary contrasts, C3 versus C1 and C2. The model is implemented in PyTorch with batched Kalman filtering; training took about 1.6\,h per fold and seed, and scoring an event took 0.38\,s.

\section{Results}

\begin{table}[t]
\centering
\small
\setlength{\tabcolsep}{3.2pt}
\begin{tabular}{@{}lcccccc@{}}
\toprule
Method & F1$\uparrow$ & FN$\downarrow$ & Rec$_N\uparrow$ & OC$\downarrow$ & SR$\downarrow$ & ECE$\downarrow$ \\
\midrule
SLDS posterior & -- & 31.4 & 88.2 & 67.5 & -- & -- \\
System/observer & -- & 14.9 & 79.6 & 49.8 & -- & -- \\
\midrule
Nominal BMS & 0.712 & 11.8 & 80.9 & 54.3 & 0.168 & 0.097 \\
Integrated BMS & 0.741 & 9.6 & 81.7 & 38.6 & 0.139 & 0.068 \\
NeuroState & 0.736 & \textbf{6.1} & 77.4 & \textbf{17.2} & \textbf{0.104} & \textbf{0.061} \\
\bottomrule
\end{tabular}
\caption{Attribution on held-out simulation generators. F1, FN and Rec$_N$ use forced choices; OC and SR (80\% coverage) score abstaining outputs; --: not applicable.}
\label{tab:sim}
\end{table}

\begin{figure}[t]
\centering
\includegraphics[width=\columnwidth]{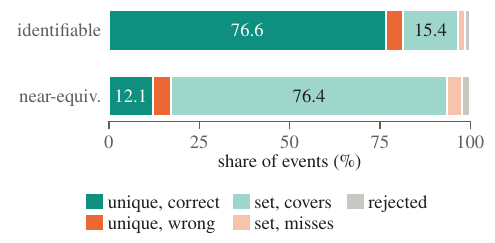}
\caption{NeuroState verdicts on simulated test events at the default operating point. A set covers when it contains the generating cause.}
\label{fig:verdicts}
\end{figure}

\begin{figure*}[t]
\centering
\includegraphics[width=\textwidth]{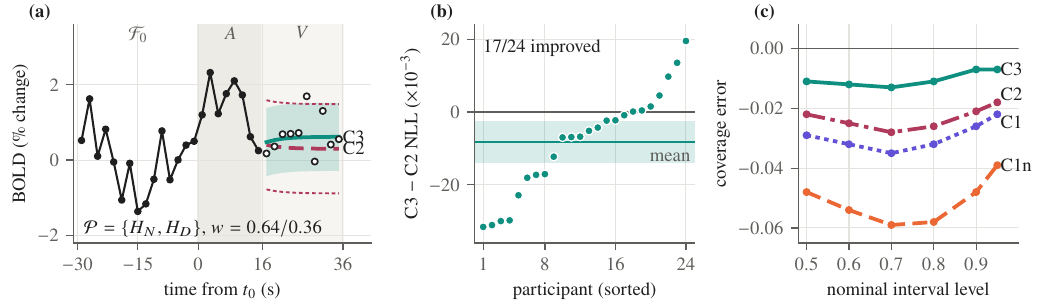}
\caption{Held-out EEG--fMRI outputs. (a) Example event: observed BOLD (open circles held out), plausible set with weights, and 90\% forecasts of stacking (dashed) and NeuroState (shaded). (b) Per-participant C3 $-$ C2 BOLD NLL with mean and 95\% CI. (c) Coverage error of central BOLD intervals.}
\label{fig:real}
\end{figure*}

\subsection{Robust Attribution Withholds Uniqueness Where Data Are Ambiguous}

Table~\ref{tab:sim} summarizes attribution on held-out generators. NeuroState gave unique verdicts for 17.2\% of near-equivalent events, against 38.6\% for integrated and 54.3\% for nominal BMS, while still giving unique verdicts for 81.3\% of the remaining events, so abstention concentrated where the observations cannot decide. Forced-choice macro-F1 was close to that of integrated BMS, since worst-case scoring adds no information when one label must be produced. The gain is in selective prediction: the risk--coverage curves separate over most of the range and meet at full coverage (Figure~\ref{fig:sim}b). Abstentions also remained informative: 94.8\% of the plausible sets for near-equivalent events and 89.0\% of the others contained the generating cause (Figure~\ref{fig:verdicts}). The price is lower neural recall: under worst-case scoring, weak switches with large hemodynamic uncertainty lose weight to $H_D$, and at the default operating point they enter $\{H_N,H_D\}$ sets. The SLDS posterior detected most switches but made 4.7 false neural attributions per recording hour, against 0.9 for NeuroState; the adapted system/observer comparison halved these errors but, like nominal BMS, stayed overconfident because it evaluates evidence at a single observation model.

\subsection{The Predictive Benefit Is a Misspecification Trade-Off}

Under correct specification ($\delta=0$) the robust rule lost 3.1 nats per event to the stronger ordinary combination, within $m_0$ (Figure~\ref{fig:sim}a). The difference crossed zero near $\delta=0.2$, peaked at the boundary of $\Uset$ and declined beyond it, falling below zero at $\delta=1.5$, as worst-case margins over $\Uset$ no longer bracket the generator. Integrated Bayes was the stronger comparator for $\delta\le0.5$ and stacking above, consistent with the design of stacking for misspecified model sets. Figure~\ref{fig:sim}c relates abstention to identifiability: the contour at which NeuroState leaves half of the events unresolved lies close to $e^*\approx0.2$, and the operating range estimated for the real data straddles it.

\begin{table}[t]
\centering
\small
\setlength{\tabcolsep}{3.4pt}
\begin{tabular}{@{}lccc@{}}
\toprule
Predictor & BOLD$\downarrow$ & $\Delta$ vs.\ C2 ($\times10^{-3}$) & EEG$\downarrow$ \\
\midrule
C0~No attribution & 1.241 & +23.9 [15.8, 32.6] & 1.087 \\
C1n~Nominal BMA & 1.226 & +8.8 [3.9, 14.1] & 1.079 \\
C1~Integrated Bayes & 1.219 & +1.9 [$-$1.2, 5.0] & 1.076 \\
C2~Stacking & 1.217 & reference & 1.077 \\
C3~NeuroState & \textbf{1.209} & \textbf{$-$8.2 [$-$13.9, $-$2.6]} & \textbf{1.075} \\
\bottomrule
\end{tabular}
\caption{Held-out forecasting on window $V$ (24 participants): NLL per BOLD region-volume and EEG feature-window; $\Delta$: participant-level difference to stacking with 95\% CI.}
\label{tab:ladder}
\end{table}

\subsection{Held-Out EEG--fMRI Forecasting}

NeuroState reduced future BOLD NLL by $8.2\times10^{-3}$ nats per region-volume relative to stacking and by $10.1\times10^{-3}$ relative to integrated Bayes, with 17 and 18 of 24 participants improving (Table~\ref{tab:ladder}). The gain over stacking is heterogeneous: a few participants contribute large gains and seven do not improve (Figure~\ref{fig:real}b). Summed over the 1{,}000 region-volumes of $V$, the mean gain is about 8 nats per event, inside the range seen in simulation at intermediate misspecification. EEG forecasts did not differ reliably, consistent with a nuisance set dominated by hemodynamic uncertainty. The robust forecasts were also better calibrated: all ordinary combinations under-covered their central intervals, nominal BMA most, while the coverage error of NeuroState stayed within 0.013 across levels (Figure~\ref{fig:real}c). The gain of integrated Bayes over nominal BMA reflects nuisance integration alone and is not credited to the robust rule.

Of the 612 events, 57.0\% received a unique verdict, 36.9\% an unresolved set and 6.0\% were rejected for poor fit. The gain was largest in the unresolved branch ($-12.0\times10^{-3}$, against $-6.0$ and $-5.0\times10^{-3}$), and scoring the rejected events with integrated Bayes instead left $-7.7\times10^{-3}$, so the result is not produced by variance inflation in the fallback. Unique verdicts were dominated by $H_0$ (193 of 349), and the most frequent unresolved set was $\{H_N,H_D\}$ (92 of 226), as in the event of Figure~\ref{fig:real}a. The offline pipeline lowered absolute NLL by about 0.033 but left the contrast similar ($-7.4\times10^{-3}$).

\begin{table}[t]
\centering
\small
\setlength{\tabcolsep}{3.0pt}
\begin{tabular}{@{}lcccc@{}}
\toprule
Injection & SLDS & Int.\ BMS & NeuroState & Class share \\
\midrule
EEG burst & 18.7 & 6.2 & \textbf{2.9} & 71.4 ($H_A$) \\
BOLD motion spike & 9.4 & 3.8 & \textbf{1.6} & 64.0 ($H_A$) \\
HRF latency shift & 12.6 & 7.9 & \textbf{4.1} & 52.3 ($H_D$) \\
Clock offset & 10.8 & 8.4 & \textbf{6.9} & 38.7 ($H_D^{\dagger}$) \\
\midrule
Latent switch & 84.1 & 76.5 & 70.8 & -- \\
\bottomrule
\end{tabular}
\caption{Injections into held-out runs: induced rise in $H_N$ attributions (points) and NeuroState's share for the injected class; last row: $H_N$ sensitivity (\%). $^{\dagger}$Should be flagged.}
\label{tab:inject}
\end{table}

\subsection{Controlled Nuisance Injections}

Because real causes are unknown, we injected known nuisance processes into copies of held-out runs, four per run and type, and measured changes relative to the unmodified run (Table~\ref{tab:inject}). NeuroState showed the smallest induced increase in neural attributions for every type and assigned most EEG bursts and motion spikes to $H_A$. About half of the latency shifts were assigned to $H_D$, and most of the rest to $\{H_N,H_D\}$ sets rather than unique $H_N$ verdicts. Clock offsets were the clearest failure: a uniform shift of BOLD timing is nearly indistinguishable from a global latency change within $A$, so 38.7\% were attributed to $H_D$, and such offsets must be corrected from synchronization records. Sensitivity to injected latent switches was lower than for integrated BMS, the cost of requiring robust support.

\begin{table}[t]
\centering
\small
\setlength{\tabcolsep}{2.6pt}
\begin{tabular}{@{}lcccc@{}}
\toprule
Variant & SR$\downarrow$ & OC$\downarrow$ & FN$\downarrow$ & Real $\Delta$ ($\times10^{-3}$) \\
\midrule
Full NeuroState & 0.104 & 17.2 & 6.1 & $-$8.2 [$-$13.9, $-$2.6] \\
\midrule
Integrated weights in $\mathcal{P}$ & 0.104 & 17.2 & 6.1 & $-$5.1 [$-$10.4, 0.3] \\
Posterior $\eta$ weights & 0.104 & 17.2 & 6.1 & $-$8.6 [$-$14.5, $-$2.7] \\
\midrule
Nominal-setting margins & 0.128 & 33.9 & 8.4 & $-$3.4 [$-$8.8, 2.1] \\
No fit screen & 0.108 & 18.1 & 6.8 & $-$6.9 [$-$12.6, $-$1.1] \\
No $H_0$ & 0.181 & 21.9 & 23.7 & $-$2.6 [$-$8.1, 2.9] \\
Fixed HRF (no $H_D$) & 0.157 & 41.3 & 19.4 & +4.3 [$-$1.0, 9.8] \\
No $H_A$ & 0.146 & 20.8 & 15.6 & $-$4.7 [$-$10.1, 0.8] \\
EEG-only evidence & 0.219 & 45.6 & 12.9 & $-$1.2 [$-$6.6, 4.1] \\
BOLD-only evidence & 0.192 & 38.7 & 10.4 & $-$3.9 [$-$9.3, 1.6] \\
\bottomrule
\end{tabular}
\caption{Ablations: simulation metrics as in Table~\ref{tab:sim} and held-out BOLD difference to stacking with 95\% CI. Rows two and three change only the forecast, not the verdicts.}
\label{tab:ablation}
\end{table}

\subsection{Ablations}

Table~\ref{tab:ablation} isolates the rule's components. Integrated rather than worst-case weights inside $\Pset$ leave the verdicts unchanged but shrink the real-data gain to an interval that includes zero, so robustness must enter the forecast weights. Posterior nuisance weights performed like the default. Margins at the nominal setting nearly doubled overconfidence, confirming the role of $\Uset$, whereas the fit screen mattered little. Removing $H_0$ inflated false neural attributions, fixing the hemodynamic response raised overconfidence and was the only variant worse than stacking, and single-modality evidence gave the highest selective risk.

\section{Discussion and Limitations}

The verdicts of NeuroState are statements about predictive support under an explicit observation model, not about neurophysiological causes, and real-data attribution cannot be scored directly. Forecasts are issued at $t_1$, after the attribution window, so the procedure is retrospective attribution followed by prospective forecasting, not online detection at $t_0$. The held-out gain is modest and heterogeneous, and 24 participants limit population-level conclusions. The rule targets misspecified observation models: when the model is accurate, integrated Bayes is preferable, and outside $\Uset$ its advantage declines. Clock offsets and hemodynamic latency remain partly confounded, so synchronization audits are a prerequisite. The linear backbone and five-hypothesis family may miss nonlinear or overlapping changes, and behavioral outcomes of the task are not in the public release, so behavioral relevance was not assessed.

\section{Conclusion}

NeuroState treats an apparent EEG--fMRI transition as a question with several admissible answers and reports a unique explanation only when robust, lag-aware evidence supports it, using the same robust weights to forecast a later, disjoint window. In simulation this reduced overconfident verdicts on near-equivalent events and gave a forecasting advantage that grew with misspecification at a bounded cost under correct specification; on held-out participants it modestly improved BOLD forecasts and calibration. Future work will replicate the procedure with an fNIRS observation model and extend the hypothesis family to overlapping and nonlinear changes.

\section{Data Availability}

All analyses use OpenNeuro ds007216, version 1.2.0 (doi:10.18112/openneuro.ds007216.v1.2.0), which is publicly available under a CC0 license.

\FloatBarrier
\bibliographystyle{aaai2027}
\bibliography{references}

\end{document}